\documentclass[letterpaper]{article} % DO NOT CHANGE THIS
\usepackage[preprint]{aaai2027}  % DO NOT CHANGE THIS
\usepackage[hyphens]{url}  % DO NOT CHANGE THIS
\usepackage{graphicx} % DO NOT CHANGE THIS
\usepackage{natbib}  % DO NOT CHANGE THIS AND DO NOT ADD ANY OPTIONS TO IT
\usepackage{caption} % DO NOT CHANGE THIS AND DO NOT ADD ANY OPTIONS TO IT
\usepackage{amsmath}   % for \substack
\usepackage{amssymb}   % for \mathbb
\usepackage{multirow}  % for multirow table
\usepackage{algorithm}
\usepackage{algorithmic}

\usepackage{newfloat}
\usepackage{listings}
\DeclareCaptionStyle{ruled}{labelfont=normalfont,labelsep=colon,strut=off} % DO NOT CHANGE THIS
\floatstyle{ruled}
\newfloat{listing}{tb}{lst}{}
\floatname{listing}{Listing}

\usepackage{booktabs}

\title{Normative Anatomical Modelling for Fair Glaucoma Diagnosis in Vision-Language Models}
\author{
    Yupeng Zhang\textsuperscript{\rm 1}\corresponding,
    Usman Naseem\textsuperscript{\rm 2},
    Jinman Kim\textsuperscript{\rm 1}
}
\affiliations{
    \textsuperscript{\rm 1}School of Computer Science, The University of Sydney, Sydney, NSW, Australia\\
    \textsuperscript{\rm 2}School of Computing, Macquarie University, Sydney, NSW, Australia\\
    yupeng.zhang@sydney.edu.au, usman.naseem@mq.edu.au, jinman.kim@sydney.edu.au
}

\begin{document}

\maketitle

\begin{abstract}
In ophthalmology, a normal cup-to-disc ratio (CDR) is inherently relative: it depends on optic disc size, which varies systematically across human populations. Consequently, vision-language models (VLMs) trained against a single population-averaged norm frequently misinterpret a physiologically large cup within a large disc as a sign of glaucoma, an error we formalise as anatomical conflation. Existing fairness paradigms mitigate bias by suppressing demographic-correlated features, thereby discarding the anatomical signals clinicians rely on to calibrate normative baselines. To resolve this, we reframe algorithmic fairness as normative modelling: predicting pathology conditioned explicitly on a patient's anatomical phenotype, mirroring clinical benchmarks such as Moorfields Regression Analysis. We propose Physio-MoE (Physiological Mixture of Experts), which infers a disc-size phenotype directly from the fundus image to soft-gate phenotype-specific LoRA experts over a frozen backbone, requiring no explicit demographic labels at inference. We first validate the clinical premise on Harvard-FairVLMed: healthy vertical CDR (vCDR) rises monotonically with disc size (Kendall $\tau = 0.41$), 84\% of healthy large-disc eyes fall inside the vCDR range of glaucomatous small-disc eyes, and phenotype-conditioned norms remove 94\% of the resulting false-positive-rate (FPR) disparity. Across three cohorts (Harvard-FairVLMed, Harvard-GF, and the Brazilian BRSET; nearly 30,000 images) and three contrastive and generative backbones, Physio-MoE improves both performance (AUC) and fairness (demographic-parity difference, DPD) over matched baselines in all nine configurations. It also significantly compresses the true-positive-rate (TPR) gap across eight Race $\times$ Gender $\times$ Age subgroups from 40.9\% to 21.0\%, demonstrating a robust path toward clinically aligned, equitable ophthalmic AI.
\end{abstract}


\section{Introduction}

\begin{figure}[t]
\centering
\includegraphics[width=\columnwidth]{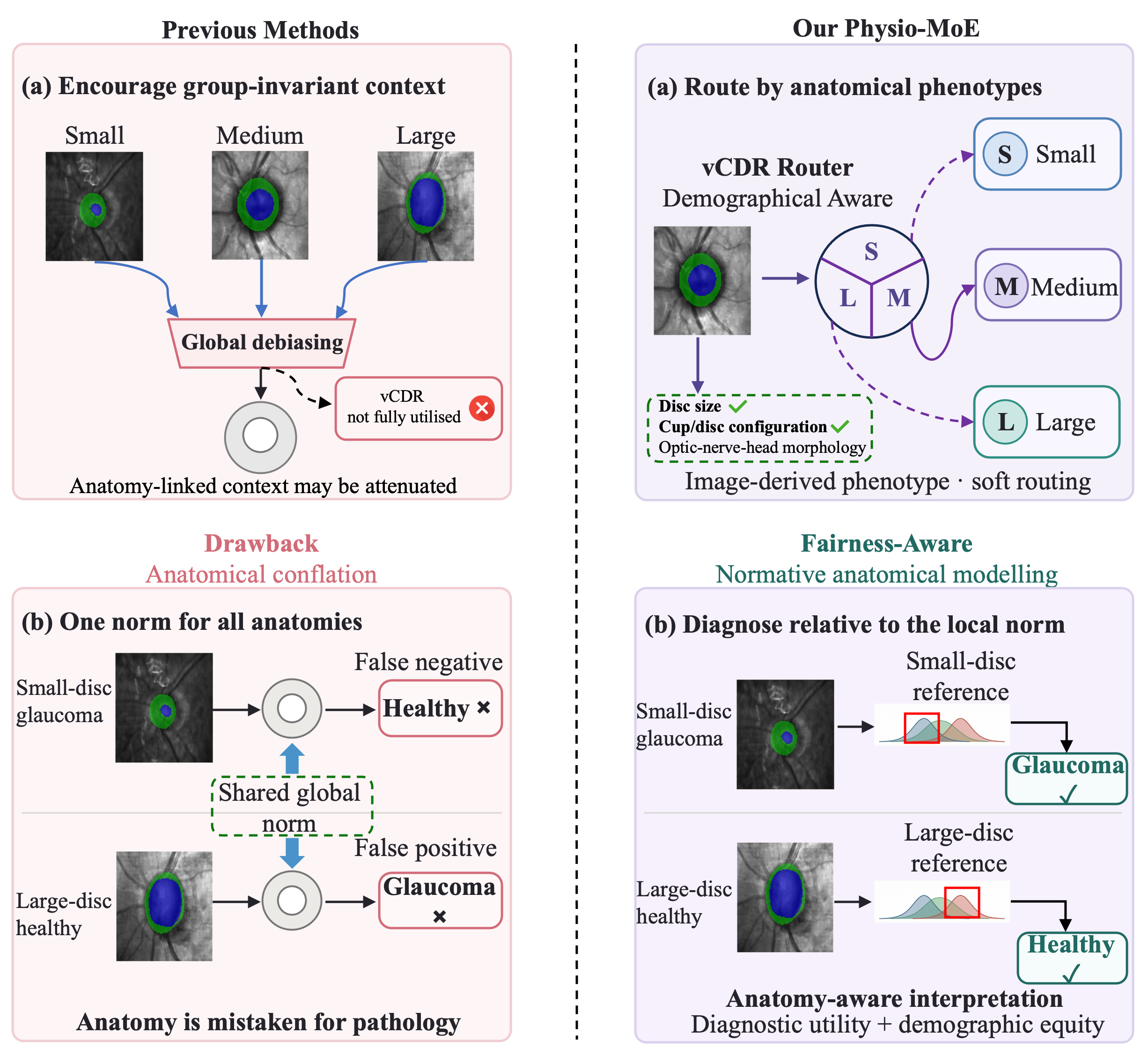}
\caption{Previous de-biasing methods remove disc-size context (a), causing a single global norm to misinterpret normal anatomical variation as disease (b). Physio-MoE first infers an image-derived anatomical phenotype and softly routes each case to the matching expert (a), then diagnoses relative to the phenotype-specific norm, yielding correct interpretations (b).}
\label{fig:teaser}
\end{figure}

In many diagnostic tasks, what counts as abnormal is defined relative to a
patient's own anatomy rather than against a population average. Glaucoma is the
canonical case. Diagnosis hinges on the cup-to-disc ratio (CDR), yet what
constitutes a ``normal'' CDR depends on optic disc size. Because mean disc areas are
${\sim}$12\% larger in Black than in White
populations~\cite{varma1994,zangwill2004,girkin2008,amerasinghe2008}, and median
vertical CDR rises from 0.33 for 1.2\,mm discs to 0.55 for 1.9\,mm
discs~\cite{crowston2004}, a fixed diagnostic cutoff therefore inflates false-positive
rates for larger-disc populations and false-negative rates for smaller-disc
ones~\cite{chaurasia2024}. Clinicians inherently account for this: Moorfields Regression
Analysis (MRA)~\cite{wollstein1998} adjusts norms by disc area and achieves
comparable specificity across racial groups~\cite{girkin2005}. Standard Vision-language
models (VLMs), however do not. They frequently flag a large cup in a large disc as pathological, a
systematic error we term \emph{anatomical conflation} (Figure~\ref{fig:teaser}, left). Consequently, rather than stripping away demographic signals to force algorithmic fairness, our proposed approach explicitly supplies the anatomical reference against which the cup should be evaluated (Figure~\ref{fig:teaser}, right).

We test this premise rather than assume it. On
Harvard-FairVLMed~\cite{luo2024fairclip}, vertical CDR among healthy eyes rises
monotonically across disc-size terciles (Kendall $\tau = 0.41$), 84.2\% of
healthy large-disc eyes fall inside the vCDR range of glaucomatous small-disc
eyes, and re-thresholding within phenotype removes 94\% of the between-group
false-positive-rate disparity. The failure is therefore one of applying a
single norm to anatomies that require different ones, not of the model encoding
race. The gradient replicates on BRSET~\cite{nakayama2024brset} under a
different population and camera, and domain pre-training does not resolve it:
EyeCLIP~\cite{shi2025eyeclip} remains the least equitable model we evaluated.

State-of-the-art fairness methods address demographic bias by suppressing
demographic-correlated
features~\cite{luo2024fairclip,gao2025fairread,sagawa2020,wang2025fairmoe}, and
recent work extends this to intersectional subgroups via relational and
hyperbolic prompt structure~\cite{qian2026hyperbolic}. Yet comprehensive
benchmarks across thousands of models~\cite{zong2023} and foundation-model
evaluations across 17 datasets~\cite{jin2024,ravindranath2024,yang2025sa} find
no method that significantly outperforms empirical risk minimisation
(ERM)~\cite{vapnik1998}, a plain training that minimises average loss with no fairness intervention. The shared flaw is treating the demographic correlation
as noise. An invariance objective is well specified only when the protected
attribute carries no task-relevant signal; here it is a proxy for a legitimate
covariate, disc size, that a clinician needs in order to set the norm at
all. Suppressing it ``can inadvertently remove clinically relevant
information''~\cite{gao2025fairread}, and disentanglement does not guarantee
fairness even in theory~\cite{locatello2019}. Na\"ive stratification, a
separate model per demographic group, avoids suppression but requires race
labels at inference and collapses for intersectional subgroups, where
combinatorial growth (race $\times$ gender $\times$ age) leaves many strata too
small for reliable estimation.

We instead reframe fairness as \emph{normative modelling}: the model must learn
what is normal for a given anatomy. Disc size is the denominator of the biomarker itself; it cannot be regressed
away as a nuisance because it sits inside the measurement. We therefore propose \textbf{Physio-MoE}, which routes
patients to phenotype-specific diagnostic experts based on disc size inferred
directly from the image. A \emph{Clinical Router}, supervised by disc-size
pseudo-labels from an independent segmenter~\cite{tian2024fairseg}, assigns each
image to a disc-size stratum without demographic metadata, and a soft gate
distributes representations across specialised low-rank adaptation (LoRA)
experts~\cite{hu2022lora}. A large-disc expert learns that substantial cupping
is physiological, while bilinear gating captures second-order
visual--anatomical interactions. Unlike MoE architectures that route by
modality~\cite{jiang2024m4oe}, domain~\cite{medmoe2024}, or demographic
label~\cite{oh2025dmoe,xu2025fairmoe}, Physio-MoE routes on an image-derived
physiological phenotype that mediates the confound, which is exactly what
permits demographic labels to be dropped at inference. The method is a
${\sim}$2--5\,M-parameter adapter over a frozen backbone, so the claim concerns
a class of models rather than one architecture: we instantiate it on a
contrastive VLM~\cite{radford2021clip} and two generative
VLMs~\cite{xue2024blip3,bai2025qwen3vl}. We work in the vision--language setting
because paired clinical notes carry the contextual signal, age, referral
reason, prior findings, that a vision-only classifier discards, and because
VLMs inherit bias from both modalities~\cite{yang2025sa}.

Our contributions are:

\begin{itemize}
\item \textbf{A reframing of fairness modelling.} We reframe medical VLM fairness from demographic
debiasing to normative modelling, and introduce \emph{anatomical conflation} to
explain why suppression-based methods fail on anatomy-dependent diagnoses.

\item \textbf{Direct evidence for the fairness.} We quantify the
disc-size/CDR gradient, show that it renders healthy large discs and
glaucomatous small discs inseparable under any single threshold, and measure how
much of the group disparity phenotype-conditioned norms remove.

\item \textbf{Physio-MoE.} A new method combining clinically supervised router with bilinear gating
and soft-gated LoRA experts that infer anatomical context from the image alone,
enabling race-agnostic inference.

\item \textbf{Evidence across cohorts, backbones, and a stated boundary.}
Across Harvard-FairVLMed, Harvard-GF~\cite{luo2024harvardgf}, and BRSET, and
across contrastive and generative backbones, Physio-MoE improves AUC (+0.1 to +10.4 points) and demographic-parity difference over the matched baseline in every configuration, with the largest gains at the intersectional level, from 40.9\%$\to$21.0\%. We also identify when normative routing does not pay: the phenotype must be resolvable in the imaging modality, and on OCT-derived RNFL maps, where no cup is imaged, conditioning contributes nothing beyond expert capacity.
\end{itemize}

\section{Method}
Let $x$ be a fundus image, $y\in\{0,1\}$ the glaucoma label, $a\in\mathcal{A}$
a demographic attribute, and $p\in\mathcal{P}$ the optic disc phenotype.
Because disc size varies systematically with demographics ($a\!\rightarrow\!p$)
and determines the normative CDR baseline
($p\!\rightarrow\!y$)~\cite{varma1994,crowston2004}, ERM conflates anatomy with
pathology by learning $P(y\mid x)$ marginalised over $p$. The clinically
correct target is $P(y\mid x,p)$: pathology conditioned on phenotype, as in
MRA~\cite{wollstein1998}. The distinction from standard fairness objectives is
that $p$ is a mediator on the path $a\!\rightarrow\!p\!\rightarrow\!y$, not a
nuisance variable. Conditioning on $p$ removes the anatomical component of the
demographic disparity while leaving pathological signal intact, whereas
enforcing invariance to $a$ necessarily also suppresses $p$.

\begin{figure*}[t]
\centering
\includegraphics[width=\textwidth]{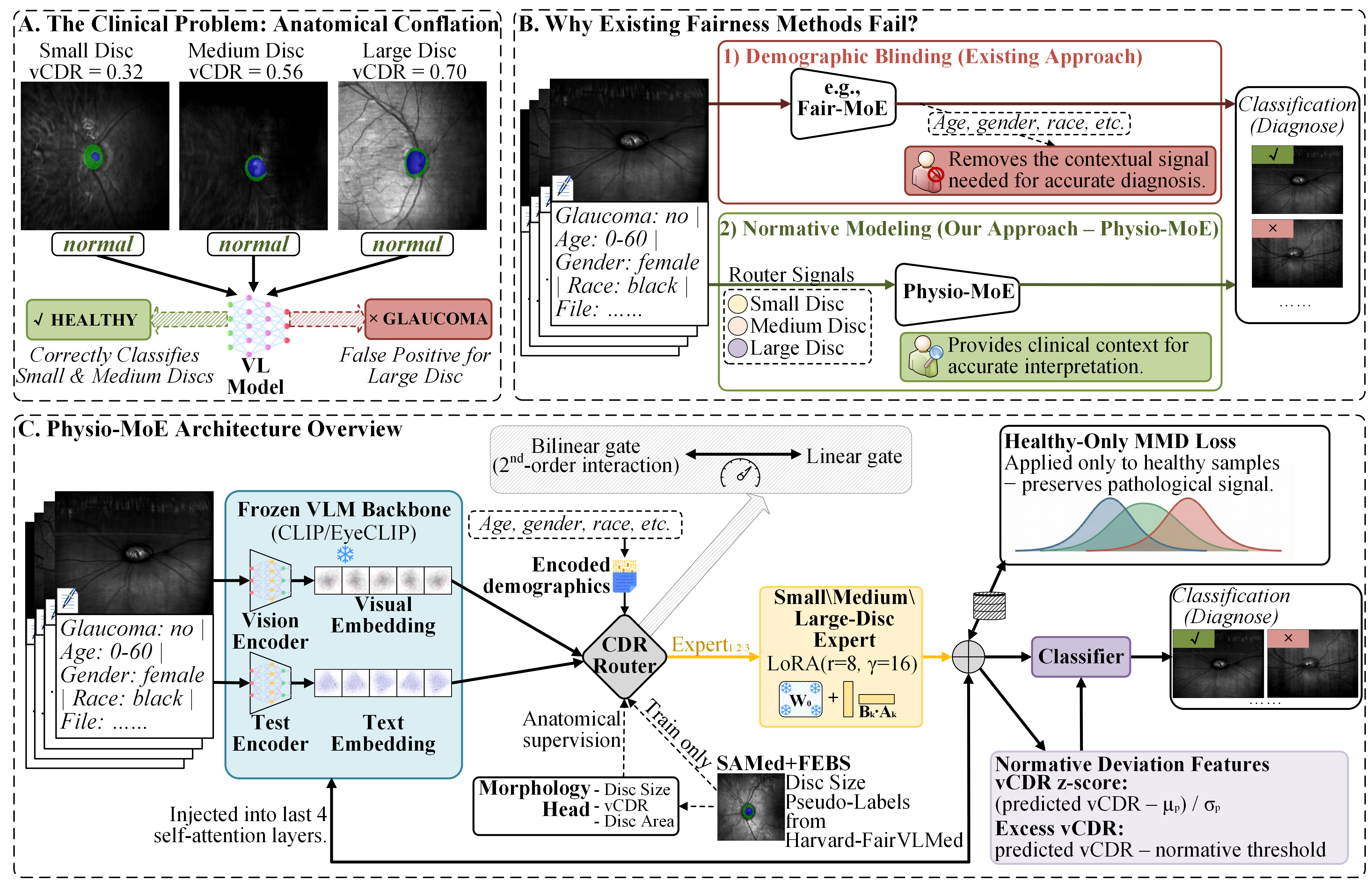}
\caption{Physio-MoE architecture. A frozen VLM backbone encodes the fundus
image and its clinical note. The Clinical Router combines the projected visual
embedding with encoded demographics through a linear and a bilinear term, and
is supervised at training time only by disc-size pseudo-labels; no segmentation
model is run at inference. Its soft gate weights $K\!=\!3$ disc-size LoRA
experts injected into the last four self-attention blocks of the vision
encoder. Normative deviation features express the predicted cup ratio relative
to the norm for its stratum, and a Healthy-Only MMD loss over a memory bank enforces demographic invariance among healthy eyes.}
\label{fig:arch}
\end{figure*}

Physio-MoE operationalises this via $K$ phenotype-specific experts combined
through soft gating, added as a lightweight adapter (${\sim}$2--5\,M
parameters, ${<}$0.2\% of any frozen backbone) on top of a frozen VLM backbone
$f_\theta$. It comprises four components (Figure~\ref{fig:arch}): a Clinical
Router that infers disc-size phenotype, $K\!=\!3$ phenotype-specific LoRA
expert adapters~\cite{hu2022lora} specialised to small, medium, and large
discs, normative deviation features that express the predicted cup ratio
relative to the norm for its stratum, and a Healthy-Only Maximum Mean
Discrepancy (MMD) fairness loss.

\subsubsection{Clinical Router.}
The router assigns soft weights over $K$ experts from the projected visual
embedding $\mathbf{v}\in\mathbb{R}^{d}$ and encoded demographics
$\mathbf{e}_m\in\mathbb{R}^{d_m}$ (age and sex only; race is excluded):
\begin{equation}
G(\mathbf{v},m)=\mathrm{Softmax}\!\big(
(1-\alpha)\,\mathbf{W}_{\!g}[\mathbf{v}\oplus\mathbf{e}_m]
+\alpha\,\mathbf{v}^{\top}\mathbf{W}_{\!bi}\,\mathbf{e}_m\big),
\end{equation}
where $\mathbf{W}_{\!g}\in\mathbb{R}^{K\times(d+d_m)}$,
$\mathbf{W}_{\!bi}\in\mathbb{R}^{d\times d_m\times K}$, $\oplus$ denotes
concatenation, and $\alpha$ is a learnable scalar initialised at $0.3$. The
linear term routes from the fused representation; the bilinear term captures
second-order visual--anatomical interactions (e.g., how cup appearance relates
to age-dependent disc morphology).

Router supervision comes from disc-size pseudo-labels produced by
SAMed~\cite{zhang2023samed} with fair error-bound scaling, fine-tuned on
Harvard-FairSeg~\cite{tian2024fairseg}. Training-split disc areas are
partitioned at the 33rd/67th percentiles into ordinal-smoothed tercile targets
$t$, and $\mathcal{L}_{\mathrm{route}}=\mathrm{KL}\big(t\,\|\,
G(\mathbf{v},m)\big)$. Two properties of this supervision matter when comparing
against baselines. It is \emph{coarse}: a three-level ordinal label, not a mask
or a continuous area. And it is \emph{training-time only}: no segmentation
model is run at inference, where the router infers phenotype from $\mathbf{v}$
alone. An auxiliary morphology head
$h_\phi(\mathbf{v})\!\rightarrow\!(\hat{A},\widehat{\mathrm{vCDR}})$ regresses
disc area and vertical CDR under a smooth-$\ell_1$ loss
$\mathcal{L}_{\mathrm{morph}}$ on standardised targets, anchoring the shared
features to anatomy rather than to appearance correlates of it.

\subsubsection{LoRA Experts.}
Each expert $E_k$ is a low-rank adapter that modulates visual representations
on a per-token basis, gated by phenotype. For a visual token representation
$z$, the adapted output is
\begin{equation}
\tilde{z}=z+\sum_{k=1}^{K}G_k(\mathbf{v},m)\,B_kA_kz\cdot\gamma/r,
\end{equation}
with rank $r\!=\!8$, scaling $\gamma\!=\!16$, and $B_k$ zero-initialised so
experts begin as identity. Adapters are injected into the query and value
projections of the final four self-attention blocks of the vision encoder;
earlier blocks are left untouched, since disc-size context is a global property
better modulated at the semantic end of the encoder. The gate is computed once
per image and applied identically at every injection site, so the effective
update is a single phenotype-weighted low-rank matrix rather than $K$
independent branches: this is why the parameter cost is $K$ rank-8 factors and
not $K$ full adapters. We use dense
(soft) gating, since disc phenotype is continuous, so borderline patients
receive interpolated expertise rather than a hard switch.

\subsubsection{Normative Deviation Features.}
Routing tells the model which norm applies; the classifier still needs the
deviation from it. From healthy training samples in each stratum we compute
normative statistics $(\mu_p,\sigma_p)$ of vCDR and a stratum-specific
threshold $\tau_p$. Using the morphology head's own prediction, we form two
scalars
\begin{equation}
s_z=\frac{\widehat{\mathrm{vCDR}}-\mu_p}{\sigma_p},
\qquad
s_e=\widehat{\mathrm{vCDR}}-\tau_p,
\end{equation}
with $\mu_p$, $\sigma_p$, and $\tau_p$ interpolated by the gate weights
$G(\mathbf{v},m)$ so the features remain differentiable and vary smoothly
across phenotype boundaries. Both are concatenated to the pooled
representation before the classifier. This is the explicit analogue of MRA: the
classifier is presented not with the raw cup ratio but with its deviation from
what is normal for that anatomy, so a vCDR of $0.70$ reads as
$s_z\!\approx\!0$ in a large disc and as a marked excess in a small one.
Because $\widehat{\mathrm{vCDR}}$ comes from the model, no segmentation is
required at test time.

\subsubsection{Healthy-Only MMD.}
We enforce demographic invariance using MMD~\cite{gretton2012mmd} computed
exclusively on healthy samples:
\begin{equation}
\mathcal{L}_{\mathrm{MMD}}=\!\!\sum_{\substack{a_i,a_j\in\mathcal{A}\\ i<j}}\!\!
\widehat{\mathrm{MMD}}^{2}\big(\mathcal{M}^{(y=0)}_{a_i},
\mathcal{M}^{(y=0)}_{a_j}\big),
\end{equation}
where $\mathcal{M}^{(y=0)}_{a}$ denotes healthy embeddings from group $a$ in a
memory bank updated via exponential moving average (EMA), with a multi-scale
RBF kernel. After phenotype-aware routing, healthy eyes from all groups should
produce similar representations; restricting MMD to healthy cases preserves the
pathological signal that may legitimately differ across groups. Each group's
bank is a FIFO queue of 1{,}024 healthy 512-d embeddings; MMD is evaluated once
a group holds 64 entries, under a sum of RBF kernels with bandwidths
$\{0.1,0.5,1,2,5\}$.

\subsubsection{Total Objective.}
\begin{equation}
\mathcal{L}=\mathcal{L}_{\mathrm{CE}}
+\lambda_r\mathcal{L}_{\mathrm{route}}
+\lambda_m\mathcal{L}_{\mathrm{morph}}
+\lambda_f\mathcal{L}_{\mathrm{MMD}}
+\lambda_b\mathcal{L}_{\mathrm{bal}}
\end{equation}
$\mathcal{L}_{\mathrm{bal}}$ is the standard load-balancing term
of~\citet{shazeer2017moe}, the squared coefficient of variation of the gate
mass $\sum_i G_k(\mathbf{v}_i,m_i)$ across a batch, which prevents the router
from collapsing onto a single expert before the morphology signal is learned.
We set $\lambda_r\!=\!0.5$, $\lambda_m\!=\!0.8$, $\lambda_f\!=\!1.0$,
$\lambda_b\!=\!0.1$ and hold them fixed across all datasets and
backbones; no per-configuration tuning is performed. Fairness losses
($\mathcal{L}_{\mathrm{MMD}}$, $\mathcal{L}_{\mathrm{bal}}$) are ramped in
linearly from epoch 7, since applying them before the router has learned
visual--anatomical alignment collapses the experts to a shared representation.
Pseudocode, the ordinal smoothing scheme, per-backbone injection sites, and a
sensitivity sweep over each $\lambda$ are in the technical appendix.

\section{Experiments}

\subsection{Experimental Setup}

\begin{table*}[t]
\centering
\setlength{\tabcolsep}{2.5pt}
\begin{tabular}{llcccccc}
\toprule
 & & \multicolumn{4}{c}{Fairness $\downarrow$} & \multicolumn{2}{c}{Diagnostic Performance $\uparrow$} \\
\cmidrule(lr){3-6} \cmidrule(lr){7-8}
Backbone & Method & DPD & DEOdds & $\Delta$TPR & $\Delta$FPR & ES-AUC & AUC \\
\midrule
CLIP (ViT-B/32) & EyeCLIP & 8.38$\pm$5.53 & 7.80$\pm$5.11 & 6.99$\pm$4.29 & 8.61$\pm$6.66 & 70.20$\pm$3.49 & 71.50$\pm$2.86 \\
\midrule
\multirow{6}{*}{CLIP (ViT-B/16)}
 & ERM         & \underline{10.47}$\pm$6.65 & 11.91$\pm$5.91 & 13.19$\pm$5.42 & 10.63$\pm$7.45 & 62.87$\pm$5.49 & 66.61$\pm$4.82 \\
 & FairCLIP    & 12.92$\pm$7.56 & 14.62$\pm$7.69 & 16.00$\pm$5.68 & 13.24$\pm$10.95 & 71.63$\pm$3.08 & 72.19$\pm$2.83 \\
 & Reweighting & 13.16$\pm$2.26 & \underline{8.35}$\pm$2.47 & \underline{6.86}$\pm$2.19 & 9.84$\pm$3.90 & \underline{74.14}$\pm$0.35 & \underline{77.74}$\pm$0.47 \\
 & GroupDRO    & 14.18$\pm$2.23 & 8.89$\pm$1.53 & 8.28$\pm$1.63 & 9.50$\pm$2.77 & \textbf{74.82}$\pm$0.93 & \textbf{79.35}$\pm$0.61 \\
 & Fair-MoE    & \underline{10.47}$\pm$5.32 & 9.99$\pm$3.60 & 13.20$\pm$4.77 & \underline{6.78}$\pm$3.98 & 68.46$\pm$3.77 & 70.02$\pm$3.12 \\
 \cmidrule(l){2-8}
 & \textbf{Ours (Physio-MoE)} & \textbf{5.86}$\pm$2.66 & \textbf{4.52}$\pm$2.53 & \textbf{4.96}$\pm$3.75 & \textbf{4.07}$\pm$2.50 & 72.77$^{*}$$\pm$2.90 & 76.97$^{*}$$\pm$0.90 \\
\midrule
\multirow{2}{*}{BLIP-3 (ViT-H/14)}
 & ERM & 10.50$\pm$2.66 & 5.84$\pm$1.86 & 4.08$\pm$1.91 & 7.89$\pm$2.56 & 76.23$\pm$2.42 & 79.44$\pm$1.81 \\
 \cmidrule(l){2-8}
 &\textbf{ Ours (Physio-MoE)} & \textbf{9.62}$\pm$3.90 & \textbf{5.48}$\pm$1.69 & \textbf{3.06}$\pm$1.54 & \textbf{7.60}$\pm$4.58 & \textbf{80.13}$\pm$0.96 & \textbf{83.33}$^{*}$$\pm$0.32 \\
\midrule
\multirow{2}{*}{Qwen3-VL (4B)}
 & ERM & 11.18$\pm$1.41 & 4.58$\pm$1.12 & 4.20$\pm$2.43 & 4.96$\pm$1.38 & \textbf{80.64}$\pm$0.59 & 82.25$\pm$0.23 \\
 \cmidrule(l){2-8}
 & \textbf{Ours (Physio-MoE)} & \textbf{8.48}$\pm$1.10 & \textbf{3.47}$\pm$1.76 & \textbf{2.77}$\pm$1.39 & \textbf{4.18}$\pm$2.75 & 80.04$\pm$1.10 & \textbf{82.99}$\pm$0.73 \\
\bottomrule
\end{tabular}
\caption{Main results and cross-architecture generality on
Harvard-FairVLMed. All values are mean$\pm$std (\%) over 5 seeds.
Significance against the corresponding ERM baseline: $^{*}p<0.05$,
$^{**}p<0.01$ (Welch's $t$, Benjamini--Hochberg corrected). Bold: best per
backbone group; underline: second best.}
\label{tab:main}
\end{table*}

\subsubsection{Datasets.}
We evaluate on three cohorts. Harvard-FairVLMed~\cite{luo2024fairclip}
comprises 10{,}000 SLO fundus images paired with clinical notes and demographic
annotations (race, sex, age, ethnicity), using the official
train\,/\,val\,/\,test split; this is the only cohort with paired free text and
with a measurable optic cup, and is therefore our primary benchmark.
Harvard-GF~\cite{luo2024harvardgf} contains 3{,}300 subjects with 2D RNFLT maps
and 3D OCT B-scans, racially balanced, with a 2{,}100\,/\,300\,/\,900 split and
both race and gender labels. BRSET~\cite{nakayama2024brset} contains 16{,}266
colour fundus photographs from 8{,}524 Brazilian patients across three
S\~{a}o Paulo centres, acquired on Nikon NF505 and Canon CR2 cameras, with age
and sex but no race field. Neither carries free-text notes; the
text branch is fed templated prompts built from available structured metadata,
so on these cohorts we are testing transfer of the visual adapter.

\subsubsection{Backbones and Baselines.}
CLIP ViT-B/16~\cite{radford2021clip}, BLIP-3 (xGen-MM-phi3-mini, ViT-H/14 +
Phi-3)~\cite{xue2024blip3}, and
Qwen3-VL-4B-Instruct~\cite{bai2025qwen3vl}, spanning contrastive and generative
architectures. We compare against two families. Strong classifiers with no fairness intervention: ERM on each of the three backbones, plus EyeCLIP~\cite{shi2025eyeclip}, an ophthalmology foundation model pre-trained on retinal images. Fairness-optimised methods: FairCLIP~\cite{luo2024fairclip}, Reweighting~\cite{cui2019classbalanced}, GroupDRO~\cite{sagawa2020}, and Fair-MoE~\cite{wang2025fairmoe}. All are reproduced from official code on identical splits.

% % \subsubsection{Baselines.}

\subsubsection{Controls.}
Two controls isolate the source of the gains: \emph{equal information}, in
which ERM, Reweighting and GroupDRO receive the same disc-size tercile labels
as an auxiliary input; and \emph{equal capacity}, a $K\!=\!1$ variant that
retains the full LoRA budget without phenotype routing. Both are reported in
the technical supplementary.

\subsubsection{Implementation.}
30 epochs, AdamW (lr $5\times10^{-5}$, weight decay $10^{-2}$), cosine
annealing, fairness losses ramped linearly from epoch 7. Configurations are
selected on validation only; the selected configuration is then run once across
5 seeds ($42\,/\,123\,/\,456\,/\,789\,/\,2024$) and we report mean $\pm$ std.
Single NVIDIA A6000 (48\,GB) and H200 (141\,GB). Code and pseudo-label
artefacts will be released.

\subsection{Evaluation Protocol}

\subsubsection{Metrics.}
\emph{Diagnostic performance}: AUC and Equity-Scaled AUC
(ES-AUC)~\cite{luo2024harvardgf}, which penalises models whose group-level AUCs
deviate from the overall AUC. \emph{Fairness}: Demographic Parity Difference
($\mathrm{DPD}=\max_{a}\mathrm{PPR}_{a}-\min_{a}\mathrm{PPR}_{a}$)~\cite{dwork2012fairness},
Difference in Equalised Odds
($\mathrm{DEOdds}=\tfrac{1}{2}(\Delta\mathrm{TPR}+\Delta\mathrm{FPR})$)~\cite{hardt2016equality},
and their components. \emph{Intersectional}: Differential
Fairness~\cite{foulds2020intersectional} and the IF-$\alpha$
ratio~\cite{ghosh2021characterizing}. Since DPD and DEOdds reward levelling down, a model equally poor for every group scores as fair, we report group-wise AUCs alongside every disparity number.

\subsubsection{Statistical Testing.}
Welch's $t$-test ($n\!=\!5$ seeds), $p<0.05$, with 95\% confidence intervals
from the $t$-distribution and Benjamini--Hochberg correction across the metric
family within each table.

\begin{table*}[t]
\centering
\setlength{\tabcolsep}{3pt}
\begin{tabular}{lccccccc}
\toprule
 & \multicolumn{2}{c}{Gender} & \multicolumn{2}{c}{Age} & \multicolumn{3}{c}{Race} \\
\cmidrule(lr){2-3} \cmidrule(lr){4-5} \cmidrule(lr){6-8}
Method & Female & Male & 0--60 & 60+ & Asian & Black & White \\
\midrule
ERM      & 64.50$\pm$4.58 & 69.26$\pm$5.15 & 58.66$\pm$4.25 & 67.18$\pm$5.59 & 70.69$\pm$5.77 & 67.27$\pm$4.09 & 65.56$\pm$5.26 \\
EyeCLIP  & 68.87$\pm$2.64 & 74.86$\pm$3.04 & 64.21$\pm$3.68 & 72.49$\pm$3.56 & 71.54$\pm$4.54 & 72.64$\pm$2.88 & 70.92$\pm$3.08 \\
FairCLIP & \underline{69.52}$\pm$2.79 & \underline{75.44}$\pm$2.89 & \underline{64.60}$\pm$3.38 & \underline{73.35}$\pm$3.16 & \underline{75.65}$\pm$3.59 & \underline{72.95}$\pm$2.94 & \underline{71.83}$\pm$3.04 \\
Fair-MoE & 67.73$\pm$3.13 & 72.91$\pm$3.22 & 61.36$\pm$4.43 & 70.87$\pm$3.41 & 74.62$\pm$4.43 & 71.56$\pm$3.99 & 69.06$\pm$3.60 \\
\cmidrule{1-8}
\textbf{Ours (Physio-MoE)} & \textbf{74.86}$^{*}$$\pm$0.41 & \textbf{79.48}$^{*}$$\pm$1.48 & \textbf{73.74}$^{**}$$\pm$1.34 & \textbf{77.62}$^{*}$$\pm$0.79 & \textbf{78.05}$^{*}$$\pm$1.64 & \textbf{73.37}$^{*}$$\pm$2.32 & \textbf{77.77}$^{*}$$\pm$0.63 \\
\midrule
\multicolumn{8}{c}{Intersectional (8 subgroups: Race $\times$ Gender $\times$ Age)} \\
\midrule
Method & \multicolumn{2}{c}{AUC Gap $\downarrow$} & \multicolumn{1}{c}{DPD $\downarrow$} & \multicolumn{2}{c}{$\Delta$TPR $\downarrow$} & DF-$\varepsilon$ $\downarrow$ & IF-$\alpha$ Ratio $\uparrow$ \\
\midrule
ERM      & \multicolumn{2}{c}{22.84$\pm$3.27} & \multicolumn{1}{c}{\underline{35.79}$\pm$10.23} & \multicolumn{2}{c}{40.93$\pm$10.03} & \underline{1.32}$\pm$0.56 & \underline{0.33}$\pm$0.13 \\
EyeCLIP  & \multicolumn{2}{c}{\underline{19.49}$\pm$2.80} & \multicolumn{1}{c}{38.01$\pm$14.47} & \multicolumn{2}{c}{\underline{40.77}$\pm$14.98} & 1.68$\pm$0.80 & 0.28$\pm$0.15 \\
FairCLIP & \multicolumn{2}{c}{20.29$\pm$2.19} & \multicolumn{1}{c}{40.46$\pm$12.34} & \multicolumn{2}{c}{44.68$\pm$11.67} & 1.56$\pm$0.64 & 0.30$\pm$0.11 \\
Fair-MoE & \multicolumn{2}{c}{21.21$\pm$5.78} & \multicolumn{1}{c}{47.09$\pm$20.11} & \multicolumn{2}{c}{49.21$\pm$17.99} & 1.53$\pm$0.29 & 0.28$\pm$0.05 \\
\cmidrule{1-8}
\textbf{Ours (Physio-MoE)} & \multicolumn{2}{c}{\textbf{16.04}$^{*}$$\pm$0.73} & \multicolumn{1}{c}{\textbf{28.00}$\pm$3.78} & \multicolumn{2}{c}{\textbf{20.97}$^{*}$$\pm$5.00} & \textbf{0.49}$^{*}$$\pm$0.09 & \textbf{0.75}$^{**}$$\pm$0.07 \\
\bottomrule
\end{tabular}
\caption{Demographic and intersectional equity on Harvard-FairVLMed
(CLIP ViT-B/16). Group-wise AUC $\uparrow$ (top) and intersectional fairness across 8 Race $\times$ Gender $\times$ Age subgroups (bottom). DF-$\varepsilon$ and
IF-$\alpha$ are unitless. Conventions otherwise as in Table~\ref{tab:main},
with correction applied within each block.}
\label{tab:equity}
\end{table*}

\begin{table}[t]
\centering
\setlength{\tabcolsep}{5pt}
\begin{tabular}{l|ccc}
\toprule
Metric & Oracle & Learned & $\Delta$ \\
\midrule
AUC $\uparrow$           & \textbf{79.04}$\pm$0.88 & 76.97$\pm$0.90 & 2.07 \\
DPD $\downarrow$         & 6.30$\pm$3.09 & \textbf{5.86}$\pm$2.66 & 0.44 \\
$\Delta$TPR $\downarrow$ & 5.68$\pm$2.11 & \textbf{4.96}$\pm$3.75 & 0.72 \\
$\Delta$FPR $\downarrow$ & 6.87$\pm$2.47 & \textbf{4.07}$\pm$2.50 & 2.80 \\
\bottomrule
\end{tabular}
\caption{Ablation on CLIP ViT-B/16. \emph{Oracle}: the router is handed the segmentation-derived disc-size bin at test time. \emph{Learned}: the Clinical Router infers it from the image, so no segmenter runs at inference. Mean $\pm$std (\%) over 5 seeds. The 2.07\% AUC gap is the price of that independence. Bold: better of the two routing modes.}
\label{tab:router}
\end{table}

\begin{table*}[t]
\centering
\setlength{\tabcolsep}{1.5pt}
\begin{tabular}{llcccccc}
\toprule
 & & \multicolumn{4}{c}{Fairness $\downarrow$} & \multicolumn{2}{c}{Diagnostic Performance $\uparrow$} \\
\cmidrule(lr){3-6} \cmidrule(lr){7-8}
Backbone & Method & DPD & DEOdds & $\Delta$TPR & $\Delta$FPR & ES-AUC & AUC \\
\midrule
\multicolumn{8}{c}{\emph{\textbf{Harvard-GF}} --- race attribute} \\
\midrule
CLIP (ViT-B/32) & EyeCLIP & 10.00$\pm$0.33 & 6.72$\pm$0.50 & 3.46$\pm$0.99 & 9.98$\pm$0.38 & 70.88$\pm$0.28 & 75.35$\pm$0.10 \\
\midrule
\multirow{6}{*}{CLIP (ViT-B/16)}
 & ERM         & \underline{6.20}$\pm$1.56 & 6.91$\pm$1.38 & 7.94$\pm$1.96 & 5.87$\pm$2.07 & 74.73$\pm$0.36 & 81.81$\pm$0.24 \\
 & FairCLIP    & 7.33$\pm$3.17 & 6.53$\pm$1.36 & 7.25$\pm$2.97 & \underline{5.82}$\pm$1.78 & 74.37$\pm$0.85 & 81.63$\pm$0.65 \\
 & Reweighting & 7.93$\pm$2.41 & 6.98$\pm$0.97 & 7.33$\pm$2.57 & 6.63$\pm$2.85 & 74.42$\pm$0.76 & 81.66$\pm$0.61 \\
 & GroupDRO    & 7.93$\pm$3.05 & 7.79$\pm$2.55 & 8.04$\pm$3.33 & 7.53$\pm$3.59 & 74.35$\pm$0.74 & 81.65$\pm$0.43 \\
 & Fair-MoE    & 6.67$\pm$1.86 & \underline{5.63}$\pm$0.88 & \underline{6.86}$\pm$2.43 & 4.39$\pm$1.12 & \underline{75.19}$\pm$0.83 & \underline{82.05}$\pm$0.31 \\
\cmidrule(l){2-8}
 & \textbf{Ours (Physio-MoE)} & \textbf{2.53}$^{**}$$\pm$0.42 & \textbf{3.06}$^{**}$$\pm$0.35 & \textbf{2.75}$^{**}$$\pm$0.46 & \textbf{3.36}$\pm$0.52 & \textbf{75.30}$\pm$0.40 & \textbf{82.93}$^{**}$$\pm$0.22 \\
\midrule
\multirow{2}{*}{BLIP-3 (ViT-H/14)}
 & ERM & 9.33$\pm$1.45 & 5.51$\pm$1.24 & 4.03$\pm$1.08 & 6.98$\pm$1.88 & 77.55$\pm$0.27 & 83.36$\pm$0.13 \\
\cmidrule(l){2-8}
 & \textbf{Ours (Physio-MoE)} & \textbf{7.20}$\pm$0.90 & \textbf{4.15}$\pm$0.41 & \textbf{3.10}$\pm$0.50 & \textbf{5.20}$\pm$0.65 & \textbf{77.70}$\pm$0.35 & \textbf{83.45}$\pm$0.28 \\
\midrule
\multirow{2}{*}{Qwen3-VL (4B)}
 & ERM & 7.40$\pm$2.62 & 5.38$\pm$0.70 & 4.79$\pm$2.21 & 5.97$\pm$2.14 & 76.30$\pm$0.78 & 82.24$\pm$0.66 \\
\cmidrule(l){2-8}
 & \textbf{Ours (Physio-MoE)} & \textbf{5.50}$\pm$0.70 & \textbf{4.00}$^{*}$$\pm$0.37 & \textbf{3.60}$\pm$0.43 & \textbf{4.40}$\pm$0.60 & \textbf{76.45}$\pm$0.30 & \textbf{82.71}$\pm$0.35 \\
\midrule
\multicolumn{8}{c}{\emph{\textbf{BRSET}} --- gender attribute} \\
\midrule
CLIP (ViT-B/32) & EyeCLIP & 5.17$\pm$0.33 & 5.70$\pm$0.42 & 6.06$\pm$0.62 & 5.34$\pm$0.32 & 59.84$\pm$0.12 & 61.10$\pm$0.05 \\
\midrule
\multirow{6}{*}{CLIP (ViT-B/16)}
 & ERM         & 1.58$\pm$0.20 & 2.17$\pm$0.46 & 3.93$\pm$0.96 & 0.42$\pm$0.16 & \underline{80.03}$\pm$0.48 & 81.25$\pm$0.29 \\
 & FairCLIP    & 1.62$\pm$0.22 & 2.53$\pm$0.50 & 4.83$\pm$1.01 & 0.24$\pm$0.16 & 79.67$\pm$0.18 & 81.17$\pm$0.16 \\
 & Reweighting & \underline{1.31}$\pm$0.20 & \underline{1.88}$\pm$0.49 & \underline{3.60}$\pm$1.05 & \underline{0.16}$\pm$0.12 & \underline{80.03}$\pm$0.47 & 81.32$\pm$0.27 \\
 & GroupDRO    & 3.75$\pm$0.70 & 3.12$\pm$0.70 & 3.82$\pm$1.21 & 2.43$\pm$0.86 & 79.52$\pm$0.25 & 81.06$\pm$0.18 \\
 & Fair-MoE    & 5.62$\pm$0.14 & 5.14$\pm$0.44 & 6.22$\pm$1.04 & 4.05$\pm$0.21 & \underline{82.66}$\pm$0.35 & \underline{83.61}$\pm$0.32 \\
\cmidrule(l){2-8}
 & \textbf{Ours (Physio-MoE)} & \textbf{0.98}$^{**}$$\pm$0.15 & \textbf{1.44}$^{*}$$\pm$0.21 & \textbf{2.75}$^{*}$$\pm$0.42 & \textbf{0.12}$^{*}$$\pm$0.08 & \textbf{82.80}$^{**}$$\pm$0.28 & \textbf{83.75}$^{**}$$\pm$0.24 \\
\midrule
\multirow{2}{*}{BLIP-3 (ViT-H/14)}
 & ERM & 4.89$\pm$0.78 & 4.13$\pm$0.44 & 4.76$\pm$0.61 & 3.51$\pm$1.08 & 83.31$\pm$0.29 & 83.87$\pm$0.35 \\
\cmidrule(l){2-8}
 & \textbf{Ours (Physio-MoE)} & \textbf{3.65}$^{*}$$\pm$0.50 & \textbf{3.09}$^{*}$$\pm$0.31 & \textbf{3.55}$^{*}$$\pm$0.48 & \textbf{2.63}$\pm$0.40 & \textbf{83.45}$\pm$0.24 & \textbf{84.00}$\pm$0.22 \\
\midrule
\multirow{2}{*}{Qwen3-VL (4B)}
 & ERM & 7.04$\pm$0.98 & 6.53$\pm$1.46 & 7.75$\pm$2.95 & 5.30$\pm$1.11 & 85.82$\pm$0.47 & 86.46$\pm$0.24 \\
\cmidrule(l){2-8}
 & \textbf{Ours (Physio-MoE)} & \textbf{5.28}$\pm$0.65 & \textbf{4.90}$\pm$0.50 & \textbf{5.81}$\pm$0.80 & \textbf{3.98}$\pm$0.60 & \textbf{85.95}$\pm$0.30 & \textbf{86.60}$\pm$0.20 \\
\bottomrule
\end{tabular}
\caption{External-cohort results. Conventions as in Table~\ref{tab:main}.}
\label{tab:external}
\end{table*}

\begin{table}[t]
\centering
\setlength{\tabcolsep}{4pt}
\begin{tabular}{lrcr}
\toprule
Rule and outcome & $n$ & OR (95\% CI) & $P$ \\
\midrule
\multicolumn{4}{l}{\emph{Raw vCDR}} \\
\quad FP, healthy  & 976 & 3.88 (2.95--5.09) & $<$0.001 \\
\quad FN, glaucoma & 1{,}023 & 0.62 (0.53--0.73) & $<$0.001 \\
\midrule
\multicolumn{4}{l}{\emph{Phenotype-normalised vCDR}} \\
\quad FP, healthy  & 976 & 1.53 (1.29--1.80) & $<$0.001 \\
\quad FN, glaucoma & 1{,}023 & 0.97 (0.85--1.10) & 0.598 \\
\bottomrule
\end{tabular}
\caption{Association between optic-disc area and controlled vCDR
decision-rule errors in the held-out Harvard-FairVLMed test set.}
\label{tab:discor}
\end{table}

\section{Results and Discussion}
 
\subsection{Disc size drives the errors that a fixed norm makes}
Before evaluating the model we test the premise directly, on the held-out
Harvard-FairVLMed test split. We apply a controlled decision rule, threshold
the vCDR under two interpretations, and regress the resulting errors on
standardised disc area (Table~\ref{tab:discor}). Under a raw vCDR rule the bias
is large and bidirectional, exactly as Figure~\ref{fig:teaser} anticipates.
Each 1-SD increase in disc area raises false-positive odds among healthy eyes
to 3.88 (95\% CI 2.95--5.09, $p\!<\!0.001$, $n\!=\!976$), and lowers
false-negative odds among glaucomatous eyes to 0.62 (0.53--0.73,
$p\!<\!0.001$, $n\!=\!1{,}023$). Equivalently, small discs are the ones
whose disease goes undetected. Replacing the raw rule with a
phenotype-normalised one eliminates the false-negative association (OR 0.97,
0.85--1.10, $p\!=\!0.598$) and attenuates the false-positive one by more than
half (OR 1.53, 1.29--1.80).

The asymmetry is informative rather than incidental. Normalisation is applied
using an estimated disc area, so residual measurement error re-introduces part
of the association; and the healthy large-disc tail contains eyes that are
genuinely difficult to call, not merely large. The residual OR of 1.53 is
therefore best read as a floor on what conditioning alone can remove, and it
calibrates what to expect from the model results that follow. The analysis
cohort (1{,}999 of 2{,}000 test images; one excluded for lacking a valid
disc-size assignment), the normalisation constants, and the regression
specification are given in the technical appendix. Harvard-FairSeg supplies
segmentation supervision only and contributes no images to this analysis.

\subsection{Main results and cross-architecture generality}
On CLIP ViT-B/16 (Table~\ref{tab:main}), Physio-MoE attains the lowest value of
all four disparity metrics, achieving DPD 5.86, DEOdds 4.52, $\Delta$TPR 4.96,
$\Delta$FPR 4.07, and improves over the matched ERM baseline on both
diagnostic measures, AUC 66.61$\rightarrow$76.97 and ES-AUC
62.87$\rightarrow$72.77 ($p\!<\!0.05$). Against the other fairness methods, the
proposed approach is a trade-off rather than a sweep, and it is worth stating plainly:
GroupDRO and Reweighting reach higher AUC (79.35, 77.74) and higher ES-AUC
(74.82, 74.14) than Physio-MoE, at DPD above 13\% and $\Delta$FPR above 9\%.
 
The split falls along a principled line. AUC and ES-AUC are threshold-free and
depend only on how a model ranks eyes; DPD, DEOdds, $\Delta$TPR and
$\Delta$FPR are all evaluated at an operating point and depend on where each
group's score distribution sits relative to it. Reweighting and GroupDRO
reweight the training loss, which sharpens ranking but leaves unchanged what a
given score means for a given anatomy, so their gains concentrate in the
threshold-free columns. Physio-MoE changes the interpretation of the score
conditional on phenotype, a shift in placement, not in ordering, so its
gains concentrate in the threshold-dependent ones. Physio-MoE is also markedly more stable: the CLIP baselines
carry seed standard deviations of $\pm$4.8 AUC and $\pm$6.7 DPD against
$\pm$0.9 and $\pm$2.7 for Physio-MoE, which matters for a clinical model whose
operating point must be fixed in advance. EyeCLIP reaches 71.50 AUC with higher violations
on all four equity metrics, indicating that domain-specific pre-training alone
does not resolve anatomical conflation.
 
The principle transfers across architectures, with a pattern worth noting. On
BLIP-3, Physio-MoE improves AUC by $+3.89$ (79.44$\rightarrow$83.33) and
reduces $\Delta$TPR by 25\%. On Qwen3-VL, where the baseline is already strong
at 82.25 AUC, the gains compress: AUC rises to 82.99, and DPD falls 24\%, while ES-AUC is essentially unchanged
(80.64$\rightarrow$80.04). Headroom shrinks as the backbone strengthens, which
is what the mechanism predicts: a higher-capacity encoder already resolves
part of the anatomical context that the router supplies explicitly.

\subsection{Demographic and intersectional equity}
Table~\ref{tab:equity} disaggregates the CLIP results. Physio-MoE gives the
highest AUC in all seven demographic columns, narrowing the maximum race-wise
gap to 4.68 points and raising the lowest-served group (Black,
67.27$\rightarrow$73.37 over ERM, $p\!<\!0.05$) rather than levelling the
others down, the failure mode that ES-AUC was designed to expose. The
largest single gain is for the 0--60 age subgroup, $+15.08$ over ERM,
consistent with younger eyes being where a population-averaged norm is least
appropriate.
 
The intersectional analysis is the sharpest contrast. Across eight Race
$\times$ Gender $\times$ Age subgroups, ERM produces a $\Delta$TPR of 40.93\%,  the gap between the best- and worst-served subgroup spans two-fifths of the
operating range, and every fairness baseline leaves it at or above 40\%,
with Fair-MoE reaching 49.21\%. Physio-MoE compresses it to 20.97\%
($p\!<\!0.05$) and raises IF-$\alpha$ from 0.33 to 0.75 ($p\!<\!0.01$), with no
intersectional supervision of any kind. This is the clearest evidence that the
mechanism is anatomical rather than demographic: routing by disc size protects
subgroups whose anatomy departs from the population mean, and those subgroups
are precisely the ones that group-wise objectives cannot reach because their
strata are too small to estimate.
 
\subsection{Generalisation across modality and population}
Table~\ref{tab:external} extend the comparison to two
external cohorts that differ from the primary benchmark along different axes.
Harvard-GF~\cite{luo2024harvardgf} is RNFLT/OCT: the optic cup is not imaged,
so the phenotype is disc geometry derived from the thickness map and the
normative variable is thickness-based rather than vCDR-based.
BRSET~\cite{nakayama2024brset} is colour fundus from a different population,
camera and referral pathway; its target is an increased-cup-disc-ratio
annotation defined by a fixed vCDR cut-off, not a clinician's glaucoma
diagnosis. Neither carries clinical notes, so both test transfer of the visual
adapter rather than the full vision--language setting.
 
The benefit transfers, but not identically. The condition for normative
conditioning to pay is narrower than ``an anatomy-dependent diagnosis'': the
phenotype and the finding it normalises must both be resolvable in the imaging
modality. The per-cohort decomposition, and the $K\!=\!1$ control that
separates conditioning from added capacity, are in the technical supplementary.
 
Where base rates differ across groups, demographic parity and error-rate
balance cannot both be satisfied~\cite{chouldechova2017,kleinberg2017inherent};
we report each method's position on that frontier, with the per-race
decomposition in the technical supplementary.
 
\subsection{What the router contributes}
The learned router beats the oracle on all three disparity metrics
(Table~\ref{tab:router}): DPD 5.86 vs 6.30, $\Delta$TPR 4.96 vs 5.68,
$\Delta$FPR 4.07 vs 6.87.
 
\subsection{Limitations}
Disc-size strata derive from segmentation pseudo-labels rather than calliper-measured areas from stereoscopic imaging, so the phenotype carries measurement error that Table~\ref{tab:discor}'s residual OR of 1.53 partly reflects. This study is also bound by data availability. Public medical imaging cohorts carrying both the demographic annotations that fairness analysis requires and the paired free text a vision--language model consumes remain scarce: only Harvard-FairVLMed has both, and all three encode binary gender, which does not reflect the diversity of gender identity. That scarcity, rather than the
method, bounds how far claims of this kind can currently be generalised.

\bibliography{aaai2027}


\end{document}